\documentclass[10pt,twocolumn,letterpaper]{article}
\usepackage[pagenumbers]{cvpr}
\ifdefined\XeTeXversion
  \usepackage[OT1]{fontenc}
\fi

\usepackage{colortbl}

\DeclareMathSizes{8.5}{8}{6}{5}

\newcommand{\paperTableFont}{\fontsize{8.5}{10}\selectfont}
\newcommand{\paperTableNoteFont}{\fontsize{7.5}{9}\selectfont}
\DeclareMathSizes{7.5}{8}{6}{5}

\usepackage{multirow}
\newlength{\ablationGroupWidth}
\AtBeginDocument{%
  \settowidth{\ablationGroupWidth}{%
    \paperTableNoteFont\bfseries\shortstack[l]{Components\\Consistency\\Training}}%
}
\newcommand{\ablationGroup}[2]{%
  \multirow{3}{\ablationGroupWidth}{\shortstack[l]{\paperTableNoteFont\bfseries #1\\
                                 \paperTableNoteFont\bfseries #2}}%
}

\makeatletter
\newcommand{\ablationRowFill}[1]{%
  \rlap{\kern\dimexpr\ablationGroupWidth+\tabcolsep\relax
    \color{#1}%
    \rule[-\dp\@arstrutbox]{\dimexpr\textwidth-\ablationGroupWidth-\tabcolsep\relax}{%
      \dimexpr\ht\@arstrutbox+\dp\@arstrutbox\relax}}%
}
\makeatother

\definecolor{cvprblue}{rgb}{0.21,0.49,0.74}
\usepackage[pagebackref,breaklinks,colorlinks,allcolors=cvprblue]{hyperref}

\title{CohereWorld: Reinforcing Spatial and Long-Horizon Consistency in Interactive World Models}
\author{%
Junyuan Xiao\textsuperscript{1}\quad
Yawen Shao\textsuperscript{2}\quad
Siyu Ren\textsuperscript{3}\quad
Xin Zhou\textsuperscript{4}\quad
Jingqi Tian\textsuperscript{1}\\
Cheng Chen\textsuperscript{4}\quad
Kepan Nan\textsuperscript{5}\quad
Chen Zhao\textsuperscript{5}\quad
Zhennan Chen\textsuperscript{5}\quad
Zhehan Kan\textsuperscript{1}\\
Yanlin Liu\textsuperscript{1}\quad
FengJiao Chen\textsuperscript{3}\quad
Xuezhi Cao\textsuperscript{3}\quad
Wenming Yang\textsuperscript{1}\thanks{Corresponding author.}\quad
Dingkang Liang\textsuperscript{4}\\[0.5em]
{\small \textsuperscript{1}Tsinghua University\qquad
\textsuperscript{2}University of Science and Technology of China}\\
{\small \textsuperscript{3}Meituan\qquad
\textsuperscript{4}Huazhong University of Science and Technology\qquad
\textsuperscript{5}Nanjing University}\\[0.3em]
{\small\textbf{Project page:} \url{https://archernsy.github.io/CohereWorld/}}%
}

\begin{document}
\maketitle
\begingroup
\raggedbottom

\makeatletter
\c@dbltopnumber=1\relax
\makeatother
\setlength{\floatsep}{8pt plus 2pt minus 2pt}
\setlength{\textfloatsep}{11pt plus 2pt minus 3pt}
\setlength{\dblfloatsep}{8pt plus 2pt minus 2pt}
\setlength{\dbltextfloatsep}{11pt plus 2pt minus 3pt}
\begin{figure*}[t]
  \centering
  \includegraphics[width=\textwidth]{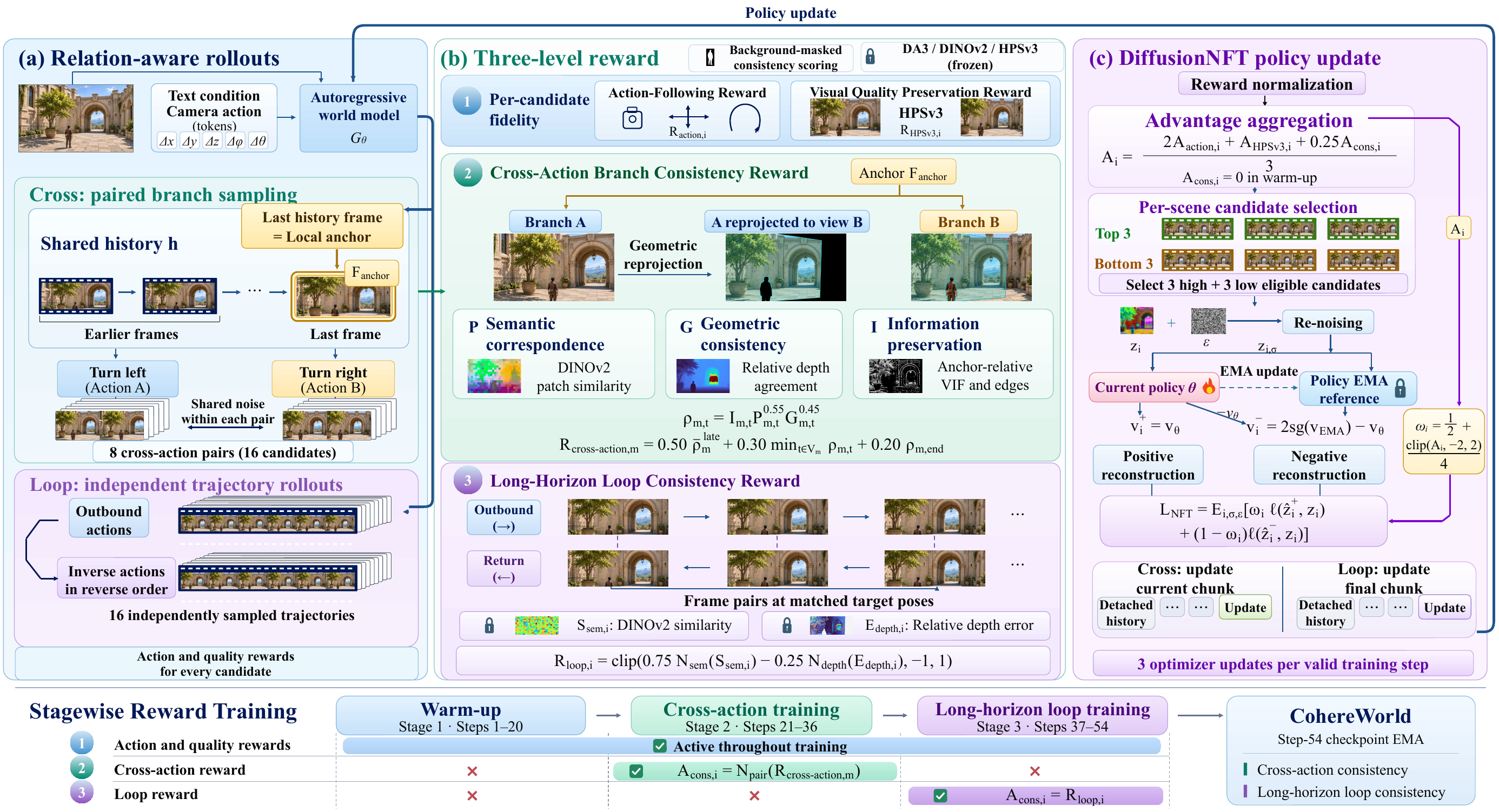}
  \caption{\textbf{Overview of CohereWorld.} Cross-action branches share a history whose last observation serves as the local anchor, while loop rollouts follow closed camera trajectories. Three-level rewards combine per-rollout action and quality scores with cross-action branch and long-horizon loop consistency. Reward-derived advantages guide per-scene candidate selection and DiffusionNFT updates. Stagewise training progresses from warm-up to cross-action and then loop training, retaining action and quality rewards throughout.}
  \label{fig:method_overview}
\end{figure*}

\begin{abstract}
Interactive video world models often struggle to preserve scene identity and geometry across viewpoint changes and extended exploration. We present CohereWorld, a reinforcement learning post-training framework that introduces two complementary rewards for spatial and long-horizon consistency. The Cross-Action Branch Consistency Reward aligns jointly visible scene content across noise-matched action branches from a shared history, while the Long-Horizon Loop Consistency Reward evaluates scene recovery at pose-matched revisits along closed camera trajectories. Both rewards combine semantic and geometric feedback, with cross-action supervision additionally anchoring information preservation to the last history observation. Together with action-following and visual-quality feedback, they form a three-level reward framework. Stagewise reward training progresses from action-and-quality warm-up to cross-action training and then loop training, with no reward evaluation or optimization at inference. We further introduce CohereBench and the accompanying CohereData to support consistency training and evaluate cross-action scene preservation and single- and repeated-loop consistency over short, medium, and long horizons. Experiments demonstrate leading cross-action and loop consistency on CohereBench and improved subject and background consistency on VBench. Systematic ablations validate the benefits of our consistency rewards and stagewise training.
\end{abstract}

\section{Introduction}
\label{sec:intro}

Advances in video foundation models~\cite{wan2025open,zhu2026wanpe} have enabled interactive video world models~\cite{kong2024hunyuanvideo,sun2025worldplay}, which generate future observations from visual history and structured controls~\cite{sun2025worldplay,he2025cameractrl}.
These models support exploration of generated environments~\cite{he2025matrixgame2,bruce2024genie}, with applications in autonomous driving~\cite{gao2024vista,hu2023gaia1}, embodied exploration~\cite{yang2023unisim,zhen2025tesseract}, and interactive content generation~\cite{valevski2025gamengen,yu2025gamefactory}.
Sustained interaction requires accurate action following, consistent scene structure and object identity, and coherent state evolution.

However, maintaining spatial and long-horizon consistency remains a central challenge.
Although current models generate realistic short clips under static or modest camera motion, they remain prone to errors under large viewpoint changes or extended exploration~\cite{wang2026worldr1,xiao2025worldmem}.
Autoregressive generation conditions each prediction on preceding outputs, allowing local errors to propagate and accumulate along the trajectory~\cite{bengio2015scheduledsampling,huang2025selfforcing}.
The resulting object deformation, disappearance, and geometric drift produce path-dependent layouts and altered landmarks upon revisiting earlier locations~\cite{xiao2025worldmem,sun2025worldplay}.
Thus, local visual realism does not guarantee a consistent world across space and time.

Prior work mitigates drift through higher-quality supervised fine-tuning (SFT) data~\cite{wang2025spatialvid,xu2026ucm}, memory mechanisms that retain past observations~\cite{xiao2025worldmem,li2025vmem}, or explicit 3D priors~\cite{ren2025gen3c,huang2025voyager}.
These approaches may increase training costs, require architectural changes, or introduce memory maintenance and geometric processing at inference~\cite{xu2026ucm,li2025vmem,ren2025gen3c}.
More recently, WorldCompass~\cite{wang2026worldcompass}, Astrolabe~\cite{zhang2026astrolabe}, and World-R1~\cite{wang2026worldr1} use reinforcement learning (RL) post-training with feedback on action following, visual preferences, or geometric consistency to refine video models.
These advances motivate consistency rewards that directly supervise scene preservation during sustained interaction.

RL post-training for action following and visual quality typically samples candidates under the same action condition and ranks them by individual rewards~\cite{wang2026worldcompass}.
Our key insight is that observations across action branches and subsequent revisits should describe a single persistent scene, motivating two complementary consistency requirements.
\textbf{Cross-action branch consistency} requires branches generated from a shared history under different actions to preserve the identity and 3D structure of jointly visible static content.
\textbf{Long-horizon loop consistency} requires recovering the previously observed static scene at matching target camera poses along a reversible trajectory, including intermediate revisits and the final return.
We use these relations to supervise online-generated candidates, reinforcing spatial and long-horizon consistency through RL post-training without architectural changes or additional SFT.

Building on this insight, we propose CohereWorld (Fig.~\ref{fig:method_overview}), an RL post-training framework with three reward levels: action following and visual quality preservation, cross-action branch consistency, and long-horizon loop consistency.
Cross-action training compares noise-matched branches from a shared history under different actions, evaluating semantic and geometric consistency over jointly visible background regions~\cite{oquab2024dinov2,lin2025depthanything3} and anchoring information preservation to the last history observation.
Loop training samples independent rollouts along reversible camera trajectories and evaluates intermediate revisits and final returns at matching target poses.
Stagewise reward training progresses from action-and-quality warm-up to cross-action and then loop training, with stage-specific rewards defining candidate advantages for DiffusionNFT updates~\cite{zheng2026diffusionnft}.
Action and quality rewards~\cite{wang2026worldcompass,ma2025hpsv3} remain active throughout, and the trained model retains the original autoregressive inference procedure~\cite{sun2025worldplay}.

\begin{figure*}[t]
  \centering
  \includegraphics[width=0.92\textwidth]{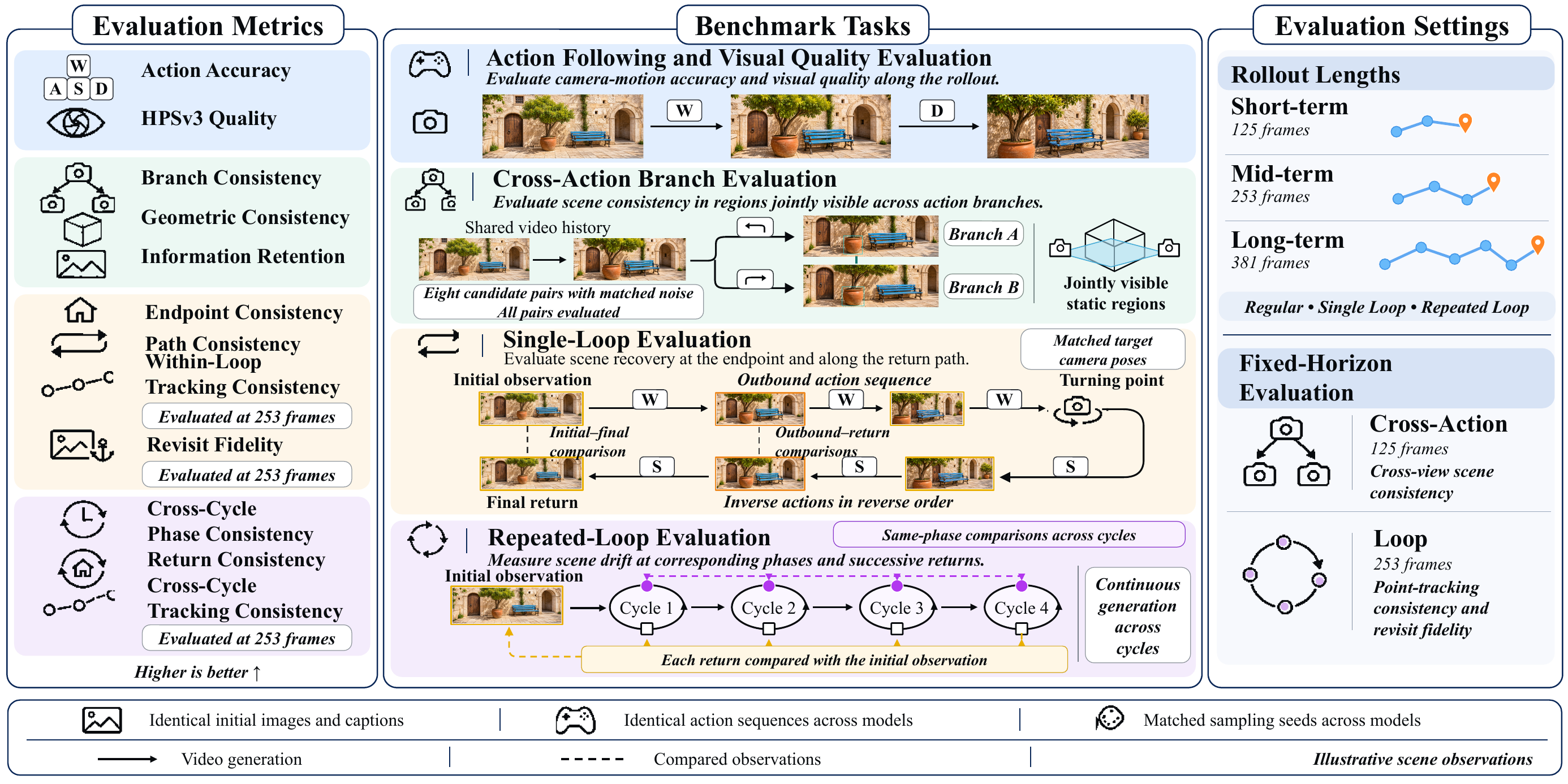}
  \caption{\textbf{CohereBench evaluation protocol.}
  Each row pairs a benchmark task with its metrics.
  The right panel summarizes the rollout lengths and fixed-horizon settings.}
  \label{fig:intactbench_overview}
\end{figure*}

We introduce CohereBench (Fig.~\ref{fig:intactbench_overview}) to systematically evaluate cross-action branch and long-horizon loop consistency.
Cross-action evaluation measures preservation of jointly visible content across branches, while single and repeated loops assess endpoint recovery, scene preservation along the path, and cross-cycle consistency across short-, mid-, and long-term settings.
Action following and visual quality are also reported.
Compared with state-of-the-art world models, CohereWorld achieves higher cross-action and multi-horizon loop consistency and visual quality scores (Table~\ref{tab:coherebench-comparison}).
VBench~\cite{huang2024vbench} shows gains in subject and background consistency (Table~\ref{tab:vbench-main}), and ablations validate our reward design and stagewise training (Table~\ref{tab:coherebench-ablation}).

Our main contributions are as follows.

\begin{enumerate}
\item \textbf{The CohereWorld post-training framework.} We derive consistency rewards from complementary cross-action branch and long-horizon revisit relations and strengthen persistent scene preservation in interactive world models through three-stage post-training.
\item \textbf{The CohereBench consistency benchmark.} We establish a unified protocol for cross-action and multi-horizon loop evaluation and construct CohereData to support systematic consistency training and evaluation.
\item \textbf{Leading spatial and long-horizon consistency.} CohereWorld achieves leading consistency performance on CohereBench and VBench, with systematic ablations validating the effectiveness of our reward design and stagewise reward training.
\end{enumerate}

\section{Related Work}
\label{sec:related_work}

\vspace{4pt}
\subsection{Interactive Video World Models}
\vspace{2pt}

Interactive video world models predict future observations from latent actions or explicit controls~\cite{bruce2024genie,valevski2025gamengen,he2025matrixgame2}. CameraCtrl and its successors condition video diffusion on camera poses for viewpoint control~\cite{he2025cameractrl,he2025cameractrl2}. To sustain generation, Diffusion Forcing uses independent noise schedules for variable-length rollouts, CausVid reduces latency through causal distillation, and Self Forcing mitigates exposure bias by training on self-generated context~\cite{chen2024diffusionforcing,yin2025causvid,huang2025selfforcing}. WorldPlay combines action control, real-time generation, and historical context for interactive exploration~\cite{sun2025worldplay}. Scene structure can still drift under large viewpoint changes or extended exploration~\cite{xiao2025worldmem,wang2026worldr1}.

\begin{figure*}[t]
  \centering
  \includegraphics[width=0.93\textwidth]{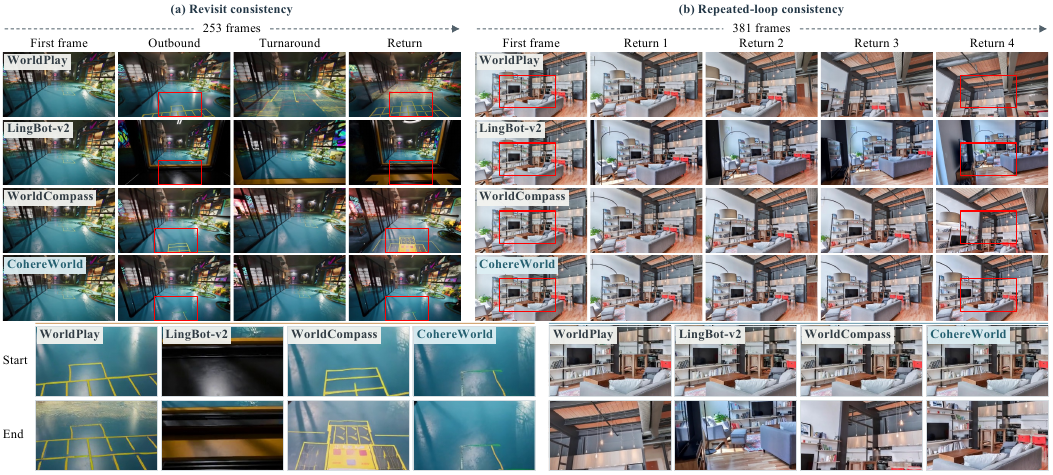}
  \caption{\textbf{Qualitative comparison on CohereBench.}
  The bottom strips enlarge the boxed regions at frames 65 and 189 for Single Loop on the left and frames 1 and 381 for Repeated Loop on the right.}
  \label{fig:qualitative-cross-loop}
\end{figure*}

\vspace{4pt}
\subsection{Spatial and Long-Horizon Consistency}
\vspace{2pt}

Spatial and long-horizon consistency has been addressed through training data, memory, and geometric constraints. SpatialVID, OmniWorld, and UCM enrich supervision with spatial annotations, multimodal data, or simulated revisits~\cite{wang2025spatialvid,zhou2026omniworld,xu2026ucm}. Memory-based approaches retrieve relevant observations~\cite{xiao2025worldmem,yu2025contextmemory,li2025vmem,jin2026videomem} or limit memory growth with compact representations~\cite{hong2025relic,shi2026honeycomb,zhu2025memorize}. Other methods guide generation with 3D caches, joint RGB and depth prediction, or point clouds~\cite{ren2025gen3c,huang2025voyager,zhao2025spatia} or enforce cross-view agreement through synchronization and epipolar attention~\cite{kuang2024cvd}. Representation alignment provides complementary training signals through geometric features, spatiotemporal relations, or modality-expert features~\cite{wu2026geometryforcing,zhang2025videorepa,xiao2026m2repa}. CohereWorld reinforces consistency through reward feedback during post-training and retains the base model's inference procedure.

\vspace{8pt}
\subsection{Reinforcement Learning for World Model Post-Training}
\vspace{4pt}

Flow-GRPO and DiffusionNFT provide optimization methods for reward-based post-training~\cite{liu2025flowgrpo,zheng2026diffusionnft}. RLIR derives action rewards from inverse dynamics, WorldCompass jointly optimizes action following and visual quality, and Astrolabe aligns distilled autoregressive video models with visual preferences~\cite{ye2025rlir,wang2026worldcompass,zhang2026astrolabe}, while geometric feedback promotes structural coherence~\cite{wang2026worldr1,he2025grndctrl,an2026vggrpo,du2026videogpa}. Other approaches learn rewards for video or embodied tasks~\cite{wang2026worldreward,peng2026reworld}, verify action execution through active exploration~\cite{li2026rewardagent}, or score dynamic consistency using 4D reconstruction and scene flow~\cite{ban2026stream4d}. Cycle-World combines reverse-prediction training with inference-time cycle guidance to mitigate drift~\cite{su2026cycleworld}. CohereWorld introduces the Cross-Action Branch Consistency Reward for action branches from a shared history and the Long-Horizon Loop Consistency Reward for pose-matched revisits. Stagewise reward training applies these objectives sequentially.

\begin{figure*}[t]
  \centering
  \includegraphics[width=0.96\textwidth]{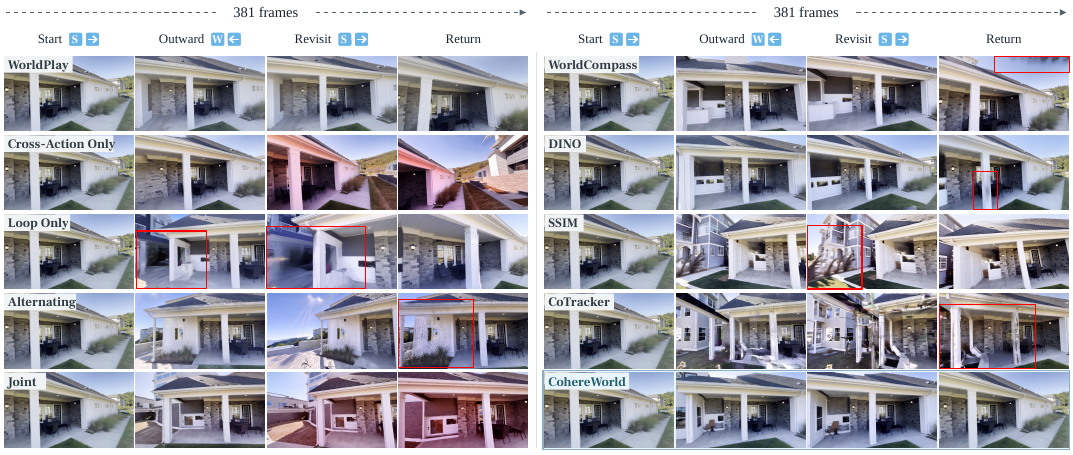}
  \caption{\textbf{Qualitative ablation on CohereBench.}
  Red boxes mark local structural distortions.}
  \label{fig:porch-branch-ablation}
\end{figure*}

\section{Method}
\label{sec:method}

CohereWorld reinforces scene preservation through cross-action branch consistency and long-horizon loop consistency. Given image--text conditioning \(c\), an autoregressive policy with parameters \(\theta\) generates video chunks from history \(h\) and camera actions \(a\). As shown in Fig.~\ref{fig:method_overview}, CohereWorld uses three reward levels: per-candidate action following and visual quality preservation, cross-action branch consistency, and long-horizon loop consistency. We score decoded observations and use the resulting rewards to guide policy updates in latent space. See Appendix~\ref{sec:supp_consistency} for supporting single-metric diagnostics. The trained model retains the original architecture and inference procedure.

\subsection{Cross-Action Branch Consistency}
\label{sec:cross_action}

To compare jointly visible content across different actions, we sample \(x^{k,m}=\mathcal G_\theta(h,a^k,c;\epsilon_m)\), where \(\mathcal G_\theta\) is the policy sampler, \(k\in\{0,1\}\) indexes actions, and \(m=1,\ldots,8\) indexes pairs. The two branches share Gaussian noise \(\epsilon_m\) within each pair, yielding 16 candidates. This pairing fixes stochastic initialization while varying actions. The last history observation serves as the local anchor \(F_{\mathrm{anchor}}\), or the conditioning image when generated history is unavailable. Frozen Depth Anything 3 (DA3)~\cite{lin2025depthanything3} jointly estimates depth and camera parameters from the context and both branches. Reprojection, visibility checks, and CohereData subject masks establish valid background correspondences.

For pair \(m\) at sampled position \(t\), we combine semantic correspondence \(P\), geometric consistency \(G\), and information preservation \(I\):
\begin{equation}
\rho_{m,t}=I_{m,t}P_{m,t}^{0.55}G_{m,t}^{0.45}.
\label{eq:cross_components}
\end{equation}
All three components lie in \([0,1]\). \(P\) compares normalized DINOv2 patch features~\cite{oquab2024dinov2} after bidirectional reprojection, weighting cosine similarities by overlap support. \(G\) combines exponentially mapped relative depth errors from bidirectional branch comparisons and both branch-to-anchor comparisons. Because two branches can agree while losing the same details, \(I\) measures information retained after reprojecting each branch to the anchor. Using masked visual information fidelity (VIF)~\cite{sheikh2006vif} and edge preservation scores \(V^k\) and \(E^k\), we set \(I=\min_k\sqrt{V^kE^k}\). Thus, agreement contributes less when either branch loses anchor detail. The Cross-Action Branch Consistency Reward is
\begin{equation}
\begin{aligned}
R_{\text{cross-action},m}
={}&0.50\,\overline{\rho}_m^{\,\mathrm{late}}
+0.30\,\min_{t\in\mathcal V_m}\rho_{m,t}\\
&+0.20\,\rho_{m,\mathrm{end}},
\end{aligned}
\label{eq:cross_action_reward}
\end{equation}
where \(\mathcal V_m\) indexes valid positions, \(\overline{\rho}_m^{\,\mathrm{late}}\) is a mean over valid positions with linearly increasing weights, and \(\rho_{m,\mathrm{end}}\) is the terminal score. The weighted mean captures overall preservation, while the worst and terminal terms retain sensitivity to localized failures and late drift. Both candidates share the normalized pair advantage in Eq.~\eqref{eq:stagewise_advantage} but retain individual action and quality advantages. See Appendices~\ref{sec:supp_rollout_scoring}--\ref{sec:supp_candidate_selection} for scoring, validity, and the terminal fallback.

\begingroup
\definecolor{coherebenchOurs}{RGB}{218,244,252}
\definecolor{coherebenchHeader}{RGB}{228,228,228}
\definecolor{coherebenchBase}{RGB}{246,246,246}
\setlength{\tabcolsep}{1pt}
\setlength{\arrayrulewidth}{0.45pt}
\renewcommand{\arraystretch}{1.03}
\makeatletter
\newcommand{\coherebenchrowfill}[1]{%
  \rlap{\color{#1}%
    \rule[-\dp\@arstrutbox]{\textwidth}{%
      \dimexpr\ht\@arstrutbox+\dp\@arstrutbox\relax}}%
}
\makeatother

\newcommand{\coherebenchmethod}[1]{\makebox[94pt][l]{#1}}
\begin{table*}[t]
\centering
\caption{\textbf{CohereBench comparison across rollout lengths.} Bold marks the highest displayed mean in each column.}
\label{tab:coherebench-comparison}
\paperTableFont
\begin{tabular*}{\textwidth}{@{\extracolsep{\fill}}lcccccc|cccccc@{}}
\toprule
 & \multicolumn{6}{c|}{\textbf{Short-term (125 frames)}} & \multicolumn{6}{c@{}}{\textbf{Mid-term (253 frames)}} \\
\cmidrule(lr){2-7}\cmidrule(l){8-13}
 & \multicolumn{2}{c}{\textbf{Regular}} & \multicolumn{2}{c}{\textbf{Single Loop}} & \multicolumn{2}{c|}{\textbf{Repeated Loop}} & \multicolumn{2}{c}{\textbf{Regular}} & \multicolumn{2}{c}{\textbf{Single Loop}} & \multicolumn{2}{c@{}}{\textbf{Repeated Loop}} \\
\coherebenchrowfill{coherebenchHeader}\coherebenchmethod{\textbf{Method}}
 & \mbox{Act. (\%)\,$\uparrow$} & \mbox{HPSv3\,$\uparrow$} & \mbox{Endpoint\,$\uparrow$} & \mbox{Path\,$\uparrow$} & \mbox{Phase\,$\uparrow$} & \mbox{Return\,$\uparrow$}
 & \mbox{Act. (\%)\,$\uparrow$} & \mbox{HPSv3\,$\uparrow$} & \mbox{Endpoint\,$\uparrow$} & \mbox{Path\,$\uparrow$} & \mbox{Phase\,$\uparrow$} & \mbox{Return\,$\uparrow$} \\
\midrule
\coherebenchrowfill{coherebenchBase}\coherebenchmethod{WorldPlay {\itshape 8B, ICML'26}} & 27.97 & 3.4900 & 0.8704 & 0.8831 & 0.8918 & 0.8829 & 26.31 & 1.2010 & 0.7988 & 0.8255 & 0.8546 & 0.8452 \\
\coherebenchmethod{WorldCompass {\itshape ICML'26}} & 34.02 & 4.5219 & 0.9019 & 0.9180 & 0.9292 & 0.9194 & 35.69 & 3.7591 & 0.8533 & 0.8879 & 0.9127 & 0.8954 \\
\coherebenchmethod{LingBot-v2 {\itshape 14B, arXiv'26}} & \textbf{80.62} & 4.6664 & 0.8607 & 0.8954 & 0.9122 & 0.9007 & \textbf{71.47} & 3.7799 & 0.7914 & 0.8401 & 0.8842 & 0.8642 \\
\cmidrule(lr){1-13}
\coherebenchrowfill{coherebenchOurs}\coherebenchmethod{\textbf{CohereWorld (Ours)}} & 49.72 & \textbf{5.0682} & \textbf{0.9103} & \textbf{0.9316} & \textbf{0.9426} & \textbf{0.9308} & 50.84 & \textbf{3.8912} & \textbf{0.8649} & \textbf{0.8979} & \textbf{0.9312} & \textbf{0.9126} \\
\bottomrule
\end{tabular*}
\par\vspace{2pt}
\setlength{\tabcolsep}{0.5pt}
\begin{tabular*}{\textwidth}{@{\extracolsep{\fill}}lcccccc|cccccc@{}}
\toprule
 & \multicolumn{6}{c|}{\textbf{Long-term (381 frames)}} & \multicolumn{6}{c@{}}{\textbf{Fixed-horizon evaluations}} \\
\cmidrule(lr){2-7}\cmidrule(l){8-13}
 & \multicolumn{2}{c}{\textbf{Regular}} & \multicolumn{2}{c}{\textbf{Single Loop}} & \multicolumn{2}{c|}{\textbf{Repeated Loop}} & \multicolumn{3}{c}{\textbf{Cross-Action \textperiodcentered{} 125 frames}} & \multicolumn{3}{c@{}}{\textbf{Loop \textperiodcentered{} 253 frames}} \\
\coherebenchrowfill{coherebenchHeader}\coherebenchmethod{\textbf{Method}}
 & \mbox{Act. (\%)\,$\uparrow$} & \mbox{HPSv3\,$\uparrow$} & \mbox{Endpoint\,$\uparrow$} & \mbox{Path\,$\uparrow$} & \mbox{Phase\,$\uparrow$} & \mbox{Return\,$\uparrow$}
 & \mbox{Cons.\,$\uparrow$} & \mbox{Geom.\,$\uparrow$} & \mbox{Info.\,$\uparrow$} & \mbox{Loop Trk.\,$\uparrow$} & \mbox{Phase Trk.\,$\uparrow$} & \mbox{Rev. Fid.\,$\uparrow$} \\
\midrule
\coherebenchrowfill{coherebenchBase}\coherebenchmethod{WorldPlay {\itshape 8B, ICML'26}} & 19.42 & $-1.0264$ & 0.7221 & 0.7831 & 0.8094 & 0.7969 & 0.2594 & 0.6740 & 0.3162 & 0.4162 & 0.4416 & 0.1733 \\
\coherebenchmethod{WorldCompass {\itshape ICML'26}} & 33.84 & 2.6812 & 0.8007 & 0.8586 & 0.9027 & 0.8774 & 0.2840 & 0.7111 & 0.3320 & 0.4930 & 0.6058 & 0.2150 \\
\coherebenchmethod{LingBot-v2 {\itshape 14B, arXiv'26}} & \textbf{57.15} & 3.0430 & 0.7202 & 0.7773 & 0.8464 & 0.8299 & 0.2387 & 0.6362 & 0.2956 & 0.4317 & 0.5271 & 0.1478 \\
\cmidrule(lr){1-13}
\coherebenchrowfill{coherebenchOurs}\coherebenchmethod{\textbf{CohereWorld (Ours)}} & 47.80 & \textbf{3.3587} & \textbf{0.8440} & \textbf{0.8700} & \textbf{0.9199} & \textbf{0.9003} & \textbf{0.2855} & \textbf{0.7299} & \textbf{0.3355} & \textbf{0.5675} & \textbf{0.6984} & \textbf{0.2516} \\
\bottomrule
\end{tabular*}
\end{table*}
\endgroup

\subsection{Long-Horizon Loop Consistency}
\label{sec:loop_consistency}

We construct a closed camera trajectory \(\Gamma=(\Delta_1,\ldots,\Delta_{L_{\mathrm{out}}},\allowbreak\Delta_{L_{\mathrm{out}}}^{-1},\ldots,\Delta_1^{-1})\) by following the \(L_{\mathrm{out}}\) outbound transformations with their inverses in reverse order. The policy samples 16 complete rollouts with independent noise and histories. Cycles may repeat within the rollout budget. We pair outbound and return frames at matching target poses, covering intermediate revisits and endpoint returns, with the conditioning image anchoring the origin. Pose matching defines the intended comparison, while the action reward separately checks whether the rollout follows the controls. These comparisons constrain background consistency and allow dynamic subjects to evolve independently of camera reversal.

For rollout \(i\), \(S_{\mathrm{sem},i}\) and \(E_{\mathrm{depth},i}\) average the cosine similarity of normalized global DINOv2 features and the bidirectional relative depth error from DA3, respectively, over valid subject-masked revisit pairs. The Long-Horizon Loop Consistency Reward is
\begin{equation}
\begin{aligned}
R_{\mathrm{loop},i}
&=\operatorname{clip}\bigl(0.75\,\mathcal N_{\mathrm{sem}}(S_{\mathrm{sem},i})\\
&\hphantom{=\operatorname{clip}\bigl(}
-0.25\,\mathcal N_{\mathrm{depth}}(E_{\mathrm{depth},i}),-1,1\bigr).
\end{aligned}
\label{eq:consistency_advantages}
\end{equation}
Each \(\mathcal N\) uses the median and median absolute deviation of its own valid score pool within the scene. Cross normalizes composite pair rewards, whereas Loop normalizes semantic similarity and depth error separately before combining them. The resulting \(R_{\mathrm{loop},i}\) directly supplies the consistency advantage. Invalid or degenerate evidence yields neutral consistency feedback while preserving action and quality feedback. Repeated cycles contribute only within-cycle frame pairs to the training reward. See Appendices~\ref{sec:supp_rollout_scoring}--\ref{sec:supp_candidate_selection} for pairing and normalization.

\subsection{Stagewise Reward Training}
\label{sec:reward_optimization}

We first warm up with action and quality rewards, then add cross-action feedback and replace it with loop feedback in the final stage. Each stage inherits the preceding training state, with action and quality rewards active throughout.

Following WorldCompass~\cite{wang2026worldcompass}, \(R_{\mathrm{action},i}\) averages camera translation and rotation classification accuracies, and \(R_{\mathrm{HPSv3},i}\) penalizes the mean absolute deviation of HPSv3 scores~\cite{ma2025hpsv3} from the reference observation's score. Their normalized advantages are \(A_{\mathrm{action},i}\) and \(A_{\mathrm{HPSv3},i}\). The consistency advantage for candidate \(i\) is
\begin{equation}
A_{\mathrm{cons},i}=
\begin{cases}
0, & \text{Warm-up},\\
\mathcal N_{\mathrm{pair}}\!\left(R_{\text{cross-action},m}\right), & \text{Cross},\\
R_{\mathrm{loop},i}, & \text{Loop},
\end{cases}
\label{eq:stagewise_advantage}
\end{equation}
where \(m\) indexes the noise-matched pair containing \(i\) in Cross. We aggregate the advantages as
\begin{equation}
A_i=
\frac{2A_{\mathrm{action},i}+A_{\mathrm{HPSv3},i}+0.25A_{\mathrm{cons},i}}{3}.
\label{eq:reward_aggregation}
\end{equation}
We rank eligible candidates within each scene by \(A_i\) and select high- and low-scoring rollouts for DiffusionNFT updates~\cite{zheng2026diffusionnft}. Cross updates the current chunk, whereas Loop uses full-trajectory feedback to update the final chunk with its own detached history. See Appendices~\ref{sec:supp_candidate_selection}--\ref{sec:supp_update_schedule} for candidate selection and optimization.

\section{Benchmark}
\label{sec:data_benchmark}

\begin{table*}[t]
\centering
\caption{\textbf{VBench comparison across rollout lengths.} The short-term, mid-term, and long-term settings use 125, 253, and 381 frames, respectively. The overall mean gives equal weight to each video. Bold marks the best displayed scores for each quality metric. CohereWorld scores highest on both subject and background consistency at all three rollout lengths.}
\label{tab:vbench-main}
\paperTableFont
\definecolor{vbenchOurs}{RGB}{218,244,252}
\definecolor{vbenchHeader}{RGB}{228,228,228}
\definecolor{vbenchBase}{RGB}{246,246,246}
\setlength{\tabcolsep}{1.6pt}
\setlength{\arrayrulewidth}{0.45pt}
\renewcommand{\arraystretch}{1.00}
\makeatletter
\newcommand{\vbenchrowfill}[1]{%
  \rlap{\color{#1}%
    \rule[-\dp\@arstrutbox]{\textwidth}{%
      \dimexpr\ht\@arstrutbox+\dp\@arstrutbox\relax}}%
}
\makeatother
\begin{tabular*}{\textwidth}{@{\extracolsep{\fill}}lcccccc|cccccc@{}}
\toprule
 & \multicolumn{6}{c|}{\textbf{Short-term (125 frames)}} & \multicolumn{6}{c}{\textbf{Mid-term (253 frames)}} \\
\cmidrule(lr){2-7}\cmidrule(l){8-13}
\vbenchrowfill{vbenchHeader}\textbf{Method} & Aesth.$\uparrow$ & S.Cons$\uparrow$ & B.Cons$\uparrow$ & Img.$\uparrow$ & Mot.$\uparrow$ & Dyn. & Aesth.$\uparrow$ & S.Cons$\uparrow$ & B.Cons$\uparrow$ & Img.$\uparrow$ & Mot.$\uparrow$ & Dyn. \\
\midrule
LingBot-v2 {\itshape (14B, arXiv'26)} & 0.563 & 0.890 & 0.915 & 0.672 & 0.978 & 1.000 & 0.546 & 0.853 & 0.901 & 0.669 & 0.977 & 1.000 \\
GEN3C {\itshape (CVPR'25)} & 0.518 & 0.859 & 0.901 & 0.564 & \textbf{0.990} & 1.000 & 0.499 & 0.818 & 0.885 & 0.542 & \textbf{0.991} & 1.000 \\
\vbenchrowfill{vbenchBase}WorldPlay {\itshape (8B, ICML'26)} & 0.545 & 0.893 & 0.924 & 0.642 & 0.985 & 0.969 & 0.511 & 0.853 & 0.906 & 0.629 & 0.986 & 1.000 \\
WorldCompass {\itshape (ICML'26)} & 0.568 & 0.913 & 0.922 & 0.678 & 0.986 & 1.000 & 0.539 & 0.881 & 0.908 & 0.698 & 0.985 & 1.000 \\
\cmidrule(lr){1-13}
\vbenchrowfill{vbenchOurs}\textbf{CohereWorld (Ours)} & \textbf{0.571} & \textbf{0.920} & \textbf{0.927} & \textbf{0.679} & 0.986 & 1.000 & \textbf{0.548} & \textbf{0.887} & \textbf{0.911} & \textbf{0.700} & 0.986 & 1.000 \\
\midrule[0.85pt]
\addlinespace[1pt]
 & \multicolumn{6}{c|}{\textbf{Long-term (381 frames)}} & \multicolumn{6}{c}{\textbf{Overall Mean}} \\
\cmidrule(lr){2-7}\cmidrule(l){8-13}
\vbenchrowfill{vbenchHeader}\textbf{Method} & Aesth.$\uparrow$ & S.Cons$\uparrow$ & B.Cons$\uparrow$ & Img.$\uparrow$ & Mot.$\uparrow$ & Dyn. & Aesth.$\uparrow$ & S.Cons$\uparrow$ & B.Cons$\uparrow$ & Img.$\uparrow$ & Mot.$\uparrow$ & Dyn. \\
\midrule
LingBot-v2 {\itshape (14B, arXiv'26)} & 0.532 & 0.826 & 0.894 & 0.668 & 0.976 & 1.000 & 0.551 & 0.865 & 0.906 & 0.670 & 0.977 & 1.000 \\
GEN3C {\itshape (CVPR'25)} & 0.479 & 0.792 & 0.878 & 0.539 & \textbf{0.991} & 1.000 & 0.504 & 0.832 & 0.892 & 0.552 & \textbf{0.991} & 1.000 \\
\vbenchrowfill{vbenchBase}WorldPlay {\itshape (8B, ICML'26)} & 0.477 & 0.804 & 0.890 & 0.585 & 0.983 & 1.000 & 0.520 & 0.861 & 0.911 & 0.624 & 0.985 & 0.984 \\
WorldCompass {\itshape (ICML'26)} & 0.530 & 0.849 & 0.898 & \textbf{0.702} & 0.984 & 1.000 & 0.551 & 0.889 & 0.913 & \textbf{0.689} & 0.985 & 1.000 \\
\cmidrule(lr){1-13}
\vbenchrowfill{vbenchOurs}\textbf{CohereWorld (Ours)} & \textbf{0.537} & \textbf{0.866} & \textbf{0.903} & 0.699 & 0.985 & 1.000 & \textbf{0.557} & \textbf{0.898} & \textbf{0.917} & \textbf{0.689} & 0.986 & 1.000 \\
\bottomrule
\end{tabular*}
\end{table*}

\subsection{CohereData}
\label{sec:dataset}

CohereData combines scene conditioning with camera-action programs for consistency post-training. It comprises 4,228 training and 448 evaluation image--text records from DL3DV~\cite{Ling_2024_CVPR}, MIND~\cite{ye2026mindbenchmarkingmemoryconsistency}, Sekai~\cite{li2025sekaivideodatasetworld}, and WorldScore~\cite{Duan_2025_ICCV}, spanning real-world and game-rendered environments. The splits use distinct conditioning images and may share source sequences.

Each record contains an initial image and a Qwen3.5~\cite{qwen3.5} scene caption with action descriptions removed. For third-person inputs, Qwen2.5-VL~\cite{bai2025qwen25vltechnicalreport} and SAM2~\cite{ravi2024sam2segmentimages} provide subject masks. Paired action sequences extend a shared camera trajectory to compare jointly visible scene content, while out-and-back trajectories define revisits at matching target camera poses. Appendix~\ref{sec:supp_coheredata} illustrates the construction pipeline (Fig.~\ref{fig:supp_coheredata_overview}).

\subsection{CohereBench}
\label{sec:coherebench}
\label{sec:intactbench_tasks}
\label{sec:evaluation_protocol}

CohereBench evaluates scene preservation across viewpoints and camera revisits~\cite{xiao2025worldmem} (Fig.~\ref{fig:intactbench_overview}). It compares action branches from a shared history and, following revisit benchmarks~\cite{lian2026loopnav,ye2026mindbenchmarkingmemoryconsistency}, uses return trajectories to compare observations without reference future videos.

\paragraph{Tasks and Settings.}
\textbf{Cross-Action Branch Evaluation} measures preservation of jointly visible scene content across paired branches.
\textbf{Single-Loop Evaluation} follows one out-and-back trajectory to assess the final return and intermediate revisits at matching target poses.
\textbf{Repeated-Loop Evaluation} repeats the same trajectory four times without resetting generation to measure accumulated drift.
\textbf{Action Following and Visual Quality Evaluation} (Regular) uses ordinary action rollouts.
Regular and both loop tasks use 125, 253, and 381 frames for short-, mid-, and long-term evaluation.
Cross-Action uses 125 frames and all eight pairs matched by suffix noise.
Initial images, captions, action programs, and sampling seeds are matched across models, with results reported by task and horizon.

\paragraph{Metrics.}
Consistency scores use DINOv2 features~\cite{oquab2024dinov2}, Depth Anything 3 geometry~\cite{lin2025depthanything3}, and reprojection~\cite{asim2025met3r}.
Branch Consistency combines aligned local semantic correspondence and depth agreement over valid background regions with information retention relative to the history anchor.
We also report Geometric Consistency and Information Retention separately.
Loop scores combine global semantic similarity with a geometry score derived from bidirectional relative depth error.
For Single Loop, Endpoint Consistency compares the final and initial observations, and Path Consistency aggregates pose-matched outbound and return frame pairs.
For Repeated Loop, Cross-Cycle Phase Consistency compares later cycles with the first at matching phases, and Return Consistency compares each return with the initial image.
At 253 frames, CoTracker~\cite{karaev2024cotracker3} measures Within-Loop Tracking Consistency and Cross-Cycle Tracking Consistency.
Revisit Fidelity separately scores fixed Single Loop revisit pairs.
Regular reports Action Accuracy and HPSv3 Quality~\cite{ma2025hpsv3}, following WorldCompass~\cite{wang2026worldcompass}.
See Appendix~\ref{sec:coherebench_protocol}.

\section{Experiments}
\label{sec:experiments}

\begingroup
\definecolor{cohereAblationOurs}{RGB}{218,244,252}
\definecolor{cohereAblationHeader}{RGB}{228,228,228}
\setlength{\tabcolsep}{1pt}
\setlength{\arrayrulewidth}{0.45pt}
\renewcommand{\arraystretch}{0.96}
\makeatletter
\newcommand{\cohereAblationRow}[1]{%
  \rlap{\color{#1}%
    \rule[-\dp\@arstrutbox]{\textwidth}{%
      \dimexpr\ht\@arstrutbox+\dp\@arstrutbox\relax}}%
}
\makeatother
\newcommand{\cohereAblationMethod}[1]{\makebox[65pt][l]{#1}}
\begin{table*}[t]
\centering
\caption{\textbf{CohereBench ablation results.} The best score in each column is bolded and the second best is underlined.}
\label{tab:coherebench-ablation}
\paperTableFont
\begin{tabular*}{\textwidth}{@{}l@{\hspace{2\tabcolsep}}l@{\hspace{2\tabcolsep}\extracolsep{\fill}}cccccc|cccccc@{}}
\toprule
 & & \multicolumn{6}{c|}{\textbf{Short-term (125 frames)}} & \multicolumn{6}{c@{}}{\textbf{Mid-term (253 frames)}} \\
\cmidrule(lr){3-8}\cmidrule(l){9-14}
 & & \multicolumn{2}{c}{\textbf{Regular}} & \multicolumn{2}{c}{\textbf{Single Loop}} & \multicolumn{2}{c|}{\textbf{Repeated Loop}} & \multicolumn{2}{c}{\textbf{Regular}} & \multicolumn{2}{c}{\textbf{Single Loop}} & \multicolumn{2}{c@{}}{\textbf{Repeated Loop}} \\
\cohereAblationRow{cohereAblationHeader}\textbf{Group} & \cohereAblationMethod{\textbf{Method}}
 & \mbox{Act.\,\%\kern0.5pt$\uparrow$} & \mbox{HPSv3\kern0.5pt$\uparrow$} & \mbox{Endpoint\kern0.5pt$\uparrow$} & \mbox{Path\kern0.5pt$\uparrow$} & \mbox{Phase\kern0.5pt$\uparrow$} & \mbox{Return\kern0.5pt$\uparrow$}
 & \mbox{Act.\,\%\kern0.5pt$\uparrow$} & \mbox{HPSv3\kern0.5pt$\uparrow$} & \mbox{Endpoint\kern0.5pt$\uparrow$} & \mbox{Path\kern0.5pt$\uparrow$} & \mbox{Phase\kern0.5pt$\uparrow$} & \mbox{Return\kern0.5pt$\uparrow$} \\
\midrule
\ablationGroup{Reward}{Components} & \cohereAblationMethod{WorldCompass} & 34.02 & 4.5219 & 0.8929 & 0.9180 & 0.9292 & 0.9194 & 35.69 & 3.7591 & 0.8425 & 0.8879 & 0.9127 & 0.8954 \\
 & \cohereAblationMethod{Cross-Action Only} & 36.92 & \underline{5.1737} & 0.8846 & 0.9151 & 0.9256 & 0.9149 & 37.09 & 3.7063 & 0.8372 & 0.8789 & 0.9025 & 0.8813 \\
 & \cohereAblationMethod{Loop Only} & 41.28 & 4.4659 & \underline{0.8977} & 0.9226 & 0.9384 & 0.9271 & \underline{45.10} & 3.2111 & \underline{0.8511} & 0.8900 & 0.9170 & 0.8999 \\
\specialrule{0.25pt}{0.8pt}{0.8pt}
\ablationGroup{Training}{Strategy} & \cohereAblationMethod{Alternating} & 47.13 & 4.9541 & 0.8943 & 0.9224 & \underline{0.9408} & \underline{0.9287} & 43.64 & 3.3078 & 0.8445 & 0.8820 & 0.9213 & \underline{0.9086} \\
 & \cohereAblationMethod{Joint} & 40.12 & 4.8063 & 0.8790 & 0.9163 & 0.9303 & 0.9185 & 42.16 & 3.0600 & 0.8120 & 0.8809 & 0.8960 & 0.8741 \\
\ablationRowFill{cohereAblationOurs} & \cohereAblationMethod{\textbf{Stagewise (Ours)}} & \underline{49.72} & 5.0682 & \textbf{0.9103} & \textbf{0.9316} & \textbf{0.9426} & \textbf{0.9308} & \textbf{50.84} & \underline{3.8912} & \textbf{0.8649} & \underline{0.8979} & \textbf{0.9312} & \textbf{0.9126} \\
\specialrule{0.25pt}{0.8pt}{0.8pt}
\ablationGroup{Consistency}{Scoring} & \cohereAblationMethod{DINO} & 36.04 & 4.6842 & 0.8793 & \underline{0.9261} & 0.9354 & 0.9198 & 35.62 & 3.3145 & 0.8259 & \textbf{0.9039} & \underline{0.9299} & 0.9007 \\
 & \cohereAblationMethod{CoTracker} & 41.20 & 4.1267 & 0.8759 & 0.9072 & 0.9361 & 0.9236 & 40.03 & 2.8770 & 0.8155 & 0.8531 & 0.9002 & 0.8800 \\
 & \cohereAblationMethod{SSIM} & \textbf{49.82} & \textbf{5.3842} & 0.8805 & 0.9111 & 0.9329 & 0.9172 & 44.59 & \textbf{4.3360} & 0.8067 & 0.8719 & 0.9086 & 0.8893 \\
\bottomrule
\end{tabular*}
\par\vspace{2pt}
\setlength{\tabcolsep}{0.5pt}
\begin{tabular*}{\textwidth}{@{}l@{\hspace{2\tabcolsep}}l@{\hspace{2\tabcolsep}\extracolsep{\fill}}cccccc|cccccc@{}}
\toprule
 & & \multicolumn{6}{c|}{\textbf{Long-term (381 frames)}} & \multicolumn{6}{c@{}}{\textbf{Fixed-horizon evaluations}} \\
\cmidrule(lr){3-8}\cmidrule(l){9-14}
 & & \multicolumn{2}{c}{\textbf{Regular}} & \multicolumn{2}{c}{\textbf{Single Loop}} & \multicolumn{2}{c|}{\textbf{Repeated Loop}} & \multicolumn{3}{c}{\textbf{Cross-Action \textperiodcentered{} 125 frames}} & \multicolumn{3}{c@{}}{\textbf{Loop \textperiodcentered{} 253 frames}} \\
\cohereAblationRow{cohereAblationHeader}\textbf{Group} & \cohereAblationMethod{\textbf{Method}}
 & \mbox{Act.\,\%\kern0.5pt$\uparrow$} & \mbox{HPSv3\kern0.5pt$\uparrow$} & \mbox{Endpoint\kern0.5pt$\uparrow$} & \mbox{Path\kern0.5pt$\uparrow$} & \mbox{Phase\kern0.5pt$\uparrow$} & \mbox{Return\kern0.5pt$\uparrow$}
 & \mbox{Cons.\kern0.5pt$\uparrow$} & \mbox{Geom.\kern0.5pt$\uparrow$} & \mbox{Info.\kern0.5pt$\uparrow$} & \mbox{Loop Trk.\kern0.5pt$\uparrow$} & \mbox{Phase Trk.\kern0.5pt$\uparrow$} & \mbox{Rev. Fid.\kern0.5pt$\uparrow$} \\
\midrule
\ablationGroup{Reward}{Components} & \cohereAblationMethod{WorldCompass} & 33.84 & 2.6812 & 0.7992 & 0.8586 & 0.9027 & 0.8774 & 0.2840 & 0.7111 & 0.3320 & 0.4813 & 0.6058 & 0.2135 \\
 & \cohereAblationMethod{Cross-Action Only} & 35.41 & 3.3347 & 0.7934 & 0.8408 & 0.8856 & 0.8613 & \textbf{0.2975} & 0.7287 & \textbf{0.3465} & 0.4718 & 0.6222 & 0.2283 \\
 & \cohereAblationMethod{Loop Only} & \underline{43.87} & 2.3501 & 0.7981 & 0.8449 & 0.9041 & 0.8821 & 0.2801 & 0.7034 & 0.3297 & \underline{0.5150} & 0.6310 & 0.2374 \\
\specialrule{0.25pt}{0.8pt}{0.8pt}
\ablationGroup{Training}{Strategy} & \cohereAblationMethod{Alternating} & 39.66 & 2.4579 & \underline{0.8271} & \textbf{0.8730} & 0.9078 & \underline{0.8890} & 0.2681 & 0.7215 & 0.3148 & 0.5139 & \textbf{0.7185} & 0.2247 \\
 & \cohereAblationMethod{Joint} & 36.94 & 2.3857 & 0.7660 & 0.8366 & 0.8775 & 0.8544 & 0.2785 & 0.7111 & 0.3281 & 0.4526 & 0.6125 & 0.1997 \\
\ablationRowFill{cohereAblationOurs} & \cohereAblationMethod{\textbf{Stagewise (Ours)}} & \textbf{47.80} & \underline{3.3587} & \textbf{0.8440} & 0.8700 & \textbf{0.9199} & \textbf{0.9003} & 0.2855 & \underline{0.7299} & 0.3355 & \textbf{0.5675} & \underline{0.6984} & \textbf{0.2516} \\
\specialrule{0.25pt}{0.8pt}{0.8pt}
\ablationGroup{Consistency}{Scoring} & \cohereAblationMethod{DINO} & 36.42 & 2.4088 & 0.8102 & \underline{0.8715} & \underline{0.9122} & 0.8724 & \underline{0.2905} & \textbf{0.7392} & \underline{0.3358} & 0.5091 & 0.6632 & \underline{0.2508} \\
 & \cohereAblationMethod{CoTracker} & 34.24 & 1.9488 & 0.7215 & 0.7812 & 0.8573 & 0.8415 & 0.2565 & 0.6678 & 0.3095 & 0.4428 & 0.5878 & 0.1746 \\
 & \cohereAblationMethod{SSIM} & 42.45 & \textbf{3.7085} & 0.7251 & 0.8343 & 0.8771 & 0.8522 & 0.2683 & 0.7001 & 0.3182 & 0.3503 & 0.4891 & 0.1969 \\
\bottomrule
\end{tabular*}
\par\vspace{10pt}
\end{table*}
\endgroup

\begin{figure}[t]
  \centering
  \includegraphics[width=\linewidth]{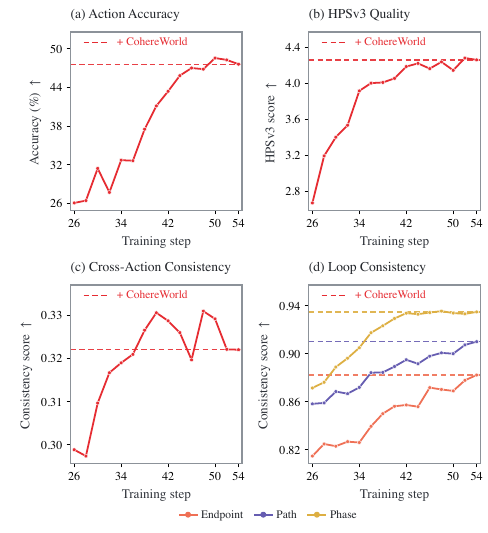}
  \caption{\textbf{Training dynamics of CohereWorld.}}
  \label{fig:training-dynamics}
\end{figure}

\subsection{Experimental Setup}
\label{sec:experimental_setup}

\paragraph{\texorpdfstring{\tenbf Implementation Details.}{Implementation Details.}}
We post-train the non-distilled 8B autoregressive HY-WorldPlay model~\cite{sun2025worldplay} on 4,228 CohereData inputs, without additional supervised fine-tuning. Following WorldCompass~\cite{wang2026worldcompass}, we use DiffusionNFT-style optimization~\cite{zheng2026diffusionnft}. Training uses 16 candidates per input and proceeds from action and quality warm-up (steps 1--20) to Cross (21--36) and Loop (37--54). Action and quality rewards remain active throughout. We evaluate the step-54 EMA checkpoint. See Appendix~\ref{sec:supp_optimization} for details.

\paragraph{\texorpdfstring{\tenbf Baselines.}{Baselines.}}
We compare with WorldPlay~\cite{sun2025worldplay}, our backbone before post-training, and WorldCompass~\cite{wang2026worldcompass}, our implementation of action and quality post-training on the same backbone. We also compare with the 14B LingBot-v2~\cite{gao2026infiniteworlds} and include GEN3C~\cite{ren2025gen3c}, which uses a 3D cache, on VBench.

\paragraph{\texorpdfstring{\tenbf Evaluation Protocol.}{Evaluation Protocol.}}
We evaluate scene consistency on CohereBench and video quality on VBench~\cite{huang2024vbench}, matching initial images, captions, action programs, and sampling seeds at \(480\times832\) resolution. CohereBench follows the task-specific horizons in Sec.~\ref{sec:coherebench}, and VBench uses Regular rollouts. Evaluation uses the same scoring configuration across models. WorldPlay, WorldCompass, and CohereWorld use 50 inference steps, while LingBot-v2 and GEN3C use 4 and 35, respectively. See Appendix~\ref{sec:coherebench_protocol} for evaluation coverage.

\subsection{Main Results}
\label{sec:main_comparisons}

\paragraph{\texorpdfstring{\tenbf Quantitative Results.}{Quantitative Results.}}
\label{sec:coherebench_results}
On CohereBench (Table~\ref{tab:coherebench-comparison}), CohereWorld achieves the highest reported means on all three Cross-Action metrics at 125 frames and on all four primary loop metrics at 125, 253, and 381 frames. Relative to WorldCompass, Geometric Consistency rises from 0.7111 to 0.7299. At 381 frames, Cross-Cycle Phase Consistency rises from 0.9027 to 0.9199, and Action Accuracy from 33.84\% to 47.80\%. CohereWorld also leads in HPSv3 Quality at all three lengths. LingBot-v2 achieves higher Action Accuracy, highlighting the distinction between following controls and preserving the scene.

\label{sec:vbench_results}
On VBench (Table~\ref{tab:vbench-main}), CohereWorld leads in subject and background consistency at every length. Its subject consistency gain over WorldCompass widens from 0.007 at 125 frames to 0.017 at 381 frames. CohereWorld also scores higher than WorldCompass on aesthetic quality at all three lengths, while WorldCompass retains slightly higher imaging quality at 381 frames. Thus, the consistency gains extend to ordinary rollouts.

\paragraph{\texorpdfstring{\tenbf Qualitative Results.}{Qualitative Results.}}
\label{sec:qualitative_dynamics}
Figure~\ref{fig:qualitative-cross-loop} illustrates errors that become apparent when comparing revisits. CohereWorld better preserves floor markings between matched outbound and return views in a 253-frame Single Loop and the layout of the sofa, shelving, and kitchen across cycles in a 381-frame Repeated Loop.

\subsection{Ablation Studies}
\label{sec:ablation_studies}
All ablations use the HY-Video-1.5 version of WorldPlay and a shared evaluation protocol (Table~\ref{tab:coherebench-ablation}).

\paragraph{\texorpdfstring{\tenbf Consistency Objectives.}{Consistency Objectives.}}
Cross-Action Only yields the highest Branch Consistency and Information Retention among ablations, with inconsistent gains on loop metrics. Relative to WorldCompass, Loop Only raises Action Accuracy at all lengths and Within-Loop Tracking Consistency from 0.4813 to 0.5150, but reduces HPSv3 Quality. Cross supervises inter-branch alignment and retention of details from the history anchor. Loop supervises pose-matched revisits and can improve tracking even when visual quality declines. These differences motivate using both objectives.

\paragraph{\texorpdfstring{\tenbf Stagewise Reward Training.}{Stagewise Reward Training.}}
Alternating-Reward Training alternates Cross and Loop tasks, while Joint-Reward Training applies both rewards to the same branching trajectories. Stagewise (Ours) improves Endpoint Consistency, Cross-Cycle Phase Consistency, Return Consistency, Action Accuracy, and HPSv3 Quality over both schedules at all three lengths. It also improves VBench subject and background consistency, while Alternating leads on Cross-Cycle Tracking Consistency. Figure~\ref{fig:porch-branch-ablation} shows better preservation of facade structure and furniture under Stagewise training.

\paragraph{\texorpdfstring{\tenbf Consistency Feedback.}{Consistency Feedback.}}
SSIM~\cite{wang2004ssim} yields the highest HPSv3 Quality, yet its 381-frame Cross-Cycle Phase Consistency trails Stagewise (0.8771 vs.\ 0.9199). CoTracker~\cite{karaev2024cotracker3} also trails Stagewise in long-horizon loop scores and VBench subject and background consistency, while DINO~\cite{oquab2024dinov2} leads in Geometric Consistency. These differences show that a higher quality score or stronger geometric agreement alone does not ensure better revisit consistency. See Appendices~\ref{sec:supp_diag_data}--\ref{sec:supp_diag_complementarity} for reward diagnostics.

\par\vspace{5pt}
Figure~\ref{fig:training-dynamics} shows the evolution of action following, visual quality, and consistency during CohereWorld post-training.
Action Accuracy, HPSv3 Quality, and loop consistency improve over the displayed interval, while Branch Consistency rises initially and subsequently remains above its initial level.

\begingroup
\interlinepenalty=10000
\par\vspace{5.5pt}
\section{Conclusion}
\label{sec:conclusion}

We presented CohereWorld, a reinforcement learning post-training framework that turns cross-action branches and long-horizon revisits into complementary consistency supervision. Its three-level reward design and stagewise training strengthen persistent scene preservation while retaining the original autoregressive inference procedure. We further introduced CohereBench and the accompanying CohereData for consistency training and evaluation. Experiments demonstrate leading cross-action and loop consistency on CohereBench and improved subject and background consistency on VBench, while ablations validate the reward design and stagewise training. Extending consistency supervision to dynamic scene evolution and object interactions is a promising direction for future work.
\par
\endgroup
\clearpage
\endgroup

\input{sec/X_suppl}

{
    \small
    \bibliographystyle{ieeenat_fullname}
    \bibliography{main}
}

\end{document}